\pdfoutput=1
\documentclass{article}

\usepackage[final,main]{neurips_2026}

\usepackage[utf8]{inputenc}
\usepackage[T1]{fontenc}
\usepackage{courier}
\usepackage{hyperref}
\usepackage{url}
\usepackage{booktabs}
\usepackage{longtable}
\usepackage{multirow}
\usepackage{makecell}
\usepackage{amsfonts}
\usepackage{amsmath}
\usepackage{amssymb}
\usepackage{nicefrac}
\usepackage{microtype}
\usepackage{xcolor}
\usepackage{array}
\usepackage{graphicx}
\usepackage{caption}
\usepackage{cleveref}

\crefname{section}{Section}{Sections}
\Crefname{section}{Section}{Sections}
\crefname{table}{Table}{Tables}
\Crefname{table}{Table}{Tables}

\newcommand{\polysplat}{PolySplat}
\newcommand{\flashgs}{FlashGS}
\newcommand{\gsplat}{gsplat}
\newcommand{\threedgs}{3DGS}
\newcommand{\flashthree}{Flash3DGS}
\newlength{\stagepanelheight}
\newlength{\stagetablepanelheight}

\title{PolySplat: Workload-Regime-Aware Rasterization for 3D Gaussian Splatting}
\author{%
  \textbf{Longzan Luo}\thanks{%
    School of Computer Science \& Beijing Key Laboratory of Software and
    Hardware Cooperative Artificial Intelligence Systems, Peking University,
    Beijing, China.}\qquad
  \textbf{Bin Cui}$^{*}$\thanks{%
    Key Lab of High Confidence Software Technologies (MOE), Peking University, Beijing, China}\qquad
  \textbf{Xupeng Miao}$^{*}$\thanks{Corresponding author.} \\
  \normalfont Peking University
  \\
  \normalfont\url{https://github.com/PKU-DAIR/PolySplat}
}

\begin{document}

\maketitle

\begin{abstract}
\noindent
Rasterization dictates the interactive budget of 3D Gaussian Splatting (3DGS). However, the comparative speed of modern CUDA rasterizers is typically evaluated on a narrow canonical benchmark, masking severe regime-dependent performance reversals. This limited scope hides three critical kernel-level bottlenecks: warp lane underutilization, exposed global-memory latency during pixel shading, and terminal-tail penalties from hardware thread scheduling. In this paper, we present PolySplat, a workload-regime-aware 3DGS rasterizer designed to overcome these inefficiencies. PolySplat introduces a warp-saturating tile-key emitter with adaptive three-way dispatch, asynchronous shared-memory staging in the render kernel, and a persistent kernel architecture with centralized atomic dispatch to strictly bound tail latency. To rigorously validate our system, we introduce an extended 76-target benchmark that achieves comprehensive workload-regime coverage by stratifying targets across extreme Gaussian counts (up to 56.5M), high resolutions (up to 9K), and six diverse scene categories. Evaluated on this comprehensive suite, PolySplat achieves dataset-balanced geometric-mean speedups of 1.42x to 7.87x over state-of-the-art rasterizers at lossless visual quality. Notably, under sustained 60Hz interaction at extreme resolutions, PolySplat strictly meets 1-vsync display deadlines where existing renderers suffer from massive queue divergence and input-to-photon lag.
\end{abstract}

\section{Introduction}
\label{sec:intro}

3D Gaussian Splatting (3DGS) has firmly established itself as the standard representation for real-time, photorealistic novel-view synthesis~\citep{kerbl2023_3dgs,chen2024_3dgssurvey,wu2024_3dgsadvances,ye2024_gsplat,feng2024_flashgs,wang2025_flash3dgs}. However, as its application scope expands---ranging from multi-megapixel head-mounted displays~\citep{franke2025_vrsplatting} and tens of millions of primitives in city-scale captures~\citep{kerbl2024_hierarchical,liu2024_citygaussian} to generative world models~\citep{zhao2025_drivedreamer4d}---the 3DGS rasterizer is being pushed far beyond its original design boundaries. In these advanced regimes, sustained 60~Hz interaction demands a strict 16.67~ms per-frame budget. A deviation of just a few milliseconds can shift a system from fluid responsiveness into a queue-divergent state, where input-to-photon latency balloons from milliseconds to seconds. As workloads diversify across extreme resolutions and primitive counts, a critical question arises: are current 3DGS rasterizers robust and consistent across diverse workload regimes, or do their performance characteristics vary significantly across regimes?

Our analysis reveals strong evidence for the latter. We demonstrate that simply holding a scene fixed while shifting its Gaussian count and rendering resolution can invert the wall-clock performance ordering of two leading open-source rasterizers, \flashgs~\citep{feng2024_flashgs} and \gsplat~\citep{ye2024_gsplat}. This reversal phenomenon concentrates within a specific joint workload regime---resolutions $\le 2$K combined with primitive counts $\ge 0.5$~M. Yet, the community's reliance on the standard 13-scene benchmark inherently masks this vulnerability. By clustering heavily around intermediate resolutions (1.3K to 5.2K) and primitive counts (1.0~M to 6.1~M) while excluding structurally distinct environments like aerial or city-scale scenes, the canonical benchmark biases evaluation toward a limited region of the workload space, licensing cross-regime claims that fail to hold in practice.

To unmask these hidden inefficiencies, we construct a comprehensive 76-target benchmark stratifying 72 unique scenes across extreme Gaussian counts (up to 56.5~M), high resolutions (up to 9K), and six diverse scene categories. Evaluating existing CUDA rasterizers under this expanded stress test exposes three critical, kernel-level architectural bottlenecks previously obscured by canonical coverage: (i) \textbf{Warp lane underutilization:} The heavy-tailed distribution of per-Gaussian tile coverage leaves static, per-Gaussian thread mappings severely underutilized across the dominant 2--31 tile band. (ii) \textbf{Exposed global-memory latency:} Gather-style loads for per-Gaussian features directly expose pixel shading to high memory latency. (iii) \textbf{Hardware scheduling opacity:} Standard per-tile thread-block allocation leaves terminal-phase load balancing entirely to the hardware scheduler, allowing heavy tiles to serialize and stall the entire pipeline.

To break these bottlenecks, we present PolySplat, a forward-pass rasterizer intrinsically designed to be workload-regime-aware. The key insight is to decouple execution granularity from primitive granularity, allowing the renderer to dynamically match hardware utilization to workload characteristics. Specifically, PolySplat implements this philosophy at the CUDA level through three mechanisms:
\begin{itemize}
    \item \textbf{Adaptive Tile-Key Emission:} We introduce a warp-lane saturating dispatcher that dynamically routes single-tile, fragmented multi-tile, and massive multi-tile Gaussians into three specialized execution paths based on a hardware-grounded $\max_{t} \ge 32$ predicate.
    \item \textbf{Asynchronous Shared-Memory Staging:} We decouple pixel throughput from gather latency by overlapping Gaussian-feature loads with shading execution directly inside the render kernel.
    \item \textbf{Centralized Persistent Scheduling:} By employing a persistent kernel architecture with an atomic global dispatch queue, we mathematically bound the terminal-phase tail latency to the cost of the single heaviest tile.
\end{itemize}

Evaluated across our stratified 76-target benchmark, \polysplat\ establishes a new state of the art. Crucially, unlike existing rasterizers that suffer from localized performance reversals, \polysplat's adaptive architecture ensures robust acceleration across the entire workload space. It achieves dataset-balanced geometric-mean speedups of $1.42\times$, $2.47\times$, $5.18\times$, and $7.87\times$ over \flashgs, \gsplat, \flashthree~\citep{wang2025_flash3dgs}, and the reference \threedgs\ rasterizer at lossless visual quality. More importantly, \polysplat\ transcends mere quantitative gains to deliver a qualitative leap in interactive usability: under a sustained 60~Hz input trajectory at $9216 \times 6912$ on a city-scale scene, \polysplat\ strictly meets every 1-vsync deadline, entirely preventing the multi-second queue divergence that cripples existing renderers in identical settings.

\section{Related work}
\label{sec:related}

\subsection{3D Gaussian Splatting rasterizers}
\citet{kerbl2023_3dgs} established the foundational 3D Gaussian Splatting (3DGS) representation alongside a canonical tile-based forward-pass rasterizer. This reference CUDA kernel---which depth-sorts visible Gaussians and alpha-blends them per pixel---serves as the architectural baseline for most subsequent acceleration efforts. Follow-up works have largely preserved this tile-sorted alpha-blend interface while overhauling the underlying computational mechanics. We benchmark our system against four open-source implementations in this lineage: \citet{ye2024_gsplat} provide a highly modular CUDA library with PyTorch bindings tailored for training-time experimentation; \citet{feng2024_flashgs} achieve higher throughput via tighter tile assignment, kernel fusion, and memory-access tuning; and \citet{wang2025_flash3dgs} introduce axis-oriented rasterization to share arithmetic between rays, coupled with an early-sorting depth pass. 

Beyond these direct comparators, performance can also be improved by compressing the per-tile workload prior to rendering, as demonstrated by the pruning and bounds-tightening techniques of \citet{hanson2025_speedysplat}. Other efforts abandon standard GPU software pathways entirely: \citet{lee2024_gscore} introduce dedicated 3DGS hardware units to mobile rendering pipelines, \citet{li2025_gaurast} extend GPU triangle rasterizers with minimal hardware support for 3DGS, and \citet{hou2025_sortfree} and \citet{govindarajan2025_radfoam} eliminate per-frame depth sorting by fundamentally altering the rendering equation (using order-independent and ray-traced variants, respectively). To ensure our wall-clock performance and visual quality metrics remain strictly comparable to the leading reference implementations, we deliberately retain the canonical sort-then-blend architecture. Notably, our forward-pass warp-atomic design shares conceptual DNA with the backward-pass atomic scheduling proposed by \citet{durvasula2024_distwar}, representing the closest systems-level cousin to our approach.

Related concerns about reducing processing cost, allocating runtime budgets, and limiting data movement also arise in data-intensive systems~\citep{wan2024_topkfim,han2025_runtimeallocation,cao2025_aion}.

\subsection{Benchmarks for novel-view synthesis}

The evaluation of 3DGS acceleration---including the four reference rasterizers discussed above and \citet{hanson2025_speedysplat}---has overwhelmingly relied on the 13-scene canonical suite from \citet{kerbl2023_3dgs}. This set amalgamates scenes from Mip-NeRF~360 \citep{barron2022_mipnerf360}, Tanks~\&~Temples \texttt{train}/\texttt{truck} \citep{knapitsch2017_tnt}, and Deep Blending \texttt{drjohnson}/\texttt{playroom} \citep{hedman2018_deepblending}. However, as detailed in \Cref{sec:extended-design}, this suite samples a critically narrow band of the (Gaussian-count, resolution) workload space and exclusively features indoor or outdoor-handheld captures. This localized clustering risks overfitting architectural designs to a specific performance bubble.

Fortunately, the broader novel-view synthesis community has produced a rich corpus of captures spanning highly diverse regimes. These include forward-facing scenes from LLFF \citep{mildenhall2019_llff} and Nerfstudio \citep{tancik2023_nerfstudio}; high-resolution domains from Zip-NeRF \citep{barron2023_zipnerf} and VR-NeRF's Eyeful Tower \citep{xu2023_vrnerf}; aerial drone footage from Mega-NeRF \citep{turki2022_meganerf}; city-scale environments from Hierarchical-3DGS \citep{kerbl2024_hierarchical} and UrbanScene3D \citep{lin2022_urbanscene3d}; multi-scene collections like DL3DV \citep{ling2024_dl3dv}; and underwater domains from SeaThru-NeRF \citep{levy2023_seathru}. Our 76-target benchmark (\Cref{sec:extended-design}) actively curates from this wider corpus, systematically stratifying targets by Gaussian count, rendering resolution, and scene category. By enforcing bucket-occupancy minimums across these axes, our benchmark ensures that cross-rasterizer performance claims are rigorously validated regime-by-regime, rather than being obscured by a globally pooled average.

\section{Workload-regime analysis and stratified benchmark}
\label{sec:benchmark}

The forward cost of 3DGS is primarily governed by Gaussian count and image resolution, which together define a \emph{workload regime}. We show below that rasterizer rankings can flip across this space, and construct a stratified benchmark that exposes the dependence.

\subsection{Empirical observation: same-scene reversals across Gaussian count and resolution}
\label{sec:hook}

We use Tanks~\&~Temples' \texttt{train}, \texttt{truck}, and \texttt{church} scenes as a concrete case study. For each scene, we extract the point cloud (PLY) at two different training iterations (7k and 30k) to create a natural shift in Gaussian count. We then render each PLY at two different resolutions, yielding a $2 \times 2$ workload grid per scene (12 measurement cells in total). Under identical hardware conditions and a uniform 20-camera sampling protocol (detailed in \Cref{sec:eval}), we measure the end-to-end (E2E) wall-clock time for both the FlashGS and gsplat rasterizers cell-by-cell.

\begin{table}[t]
\caption{FlashGS/gsplat E2E time ratios on Tanks~\&~Temples scenes, averaged over 20 cameras. Ratio $<1$ means FlashGS is faster; bold marks the low-res/30k regime where gsplat overtakes FlashGS.}
\label{tab:hook}
\centering
\footnotesize
\begin{tabular}{l r r r r}
\toprule
Scene & High-res 7k & High-res 30k & Low-res 7k & Low-res 30k \\
\midrule
\texttt{train}  & $0.703$ & $0.818$ & $0.922$ & $\mathbf{1.079}$ \\
\texttt{truck}  & $0.716$ & $0.758$ & $0.999$ & $\mathbf{1.066}$ \\
\texttt{church} & $0.654$ & $0.737$ & $0.997$ & $\mathbf{1.109}$ \\
\bottomrule
\end{tabular}
\end{table}

As shown in \Cref{tab:hook}, gsplat only outperforms FlashGS in the specific corner where low resolution coincides with high Gaussian count. In all other configurations, FlashGS matches or exceeds gsplat. 
The inversion appears only when low resolution and high Gaussian count
co-occur, showing that rasterizer rankings depend on the joint workload
regime rather than on either axis alone. Consequently, comparisons based on a limited set of workloads may not generalize beyond their coverage.

\subsection{Benchmark coverage and extended design}
\label{sec:extended-design}

The widely used 13-scene benchmark occupies a relatively narrow region of the workload space, both in terms of Gaussian count and rendering resolution, and is limited to indoor and outdoor-handheld scenes. As a result, performance comparisons derived from this benchmark primarily reflect behavior within this restricted regime.

To enable systematic evaluation, we construct an extended benchmark comprising 76 measurement targets across 72 scenes, stratified along three axes: Gaussian count (from below $0.5$M to above $50$M), resolution (from sub-1K to 9K), and scene type (extended with aerial, underwater, driving, and city-scale environments). This allows performance to be analyzed within specific regimes rather than collapsed into a single global mean.

Across this extended benchmark, the reversal observed in \Cref{sec:hook} extends well beyond a three-scene curiosity: \gsplat\ overtakes \flashgs\ on $9$ of $63$ newly added targets while no reversals occur on the canonical $13$, and every reversal falls in regime~$\mathcal{J}$ defined as long edge $\le 2$\,K and Gaussian count $\ge 0.5$\,M. The canonical suite therefore misses a localized but systematic failure mode, motivating workload-regime-aware rasterization.\label{sec:regime-verification}

\section{Warp-lane saturating tile-key emission}
\label{sec:method-preprocess}
\label{sec:tilekey}

\begin{figure}[t]
    \centering
    \includegraphics[width=\linewidth]{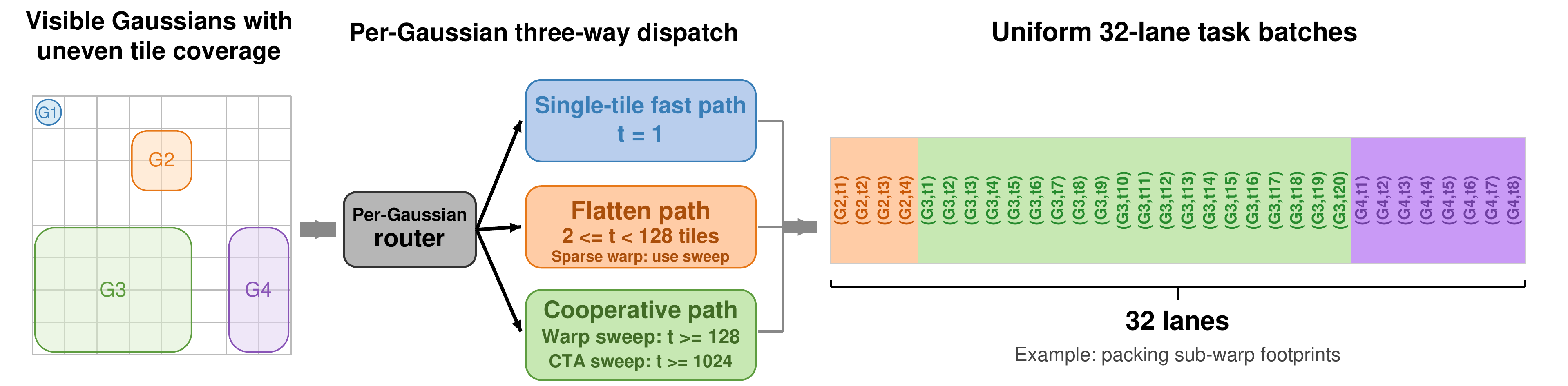}
    \caption{Adaptive three-way dispatch (\Cref{sec:tilekey}). The measured implementation flattens footprints below 128 tiles, sweeps larger footprints per warp, and uses all CTA warps from 1024 tiles. Single-tile work bypasses flatten; sparse flatten groups also use a warp sweep. The right panel illustrates packing sub-warp footprints into 32-lane task batches.}
    \label{fig:tilekey}
\end{figure}

The preprocess stage emits one $(\text{tile\_id}, \text{depth}) \mapsto \text{Gaussian\_id}$ pair for each tile passing the intersection test within a visible Gaussian's projected bounding box (bbox). Across representative scenes, tile coverage concentrates well below the 32-lane warp width: the median Gaussian covers only 3--5 tiles, 7.2\%--20.9\% touch a single tile, and 77.8\%--84.8\% fall in the 2--31 range. Since the conventional one-warp-per-Gaussian schedule activates only $\min(t, 32)$ lanes per Gaussian, this dominant sub-warp population drives average lane utilization below one-third, severely bottlenecking the entire stage.

\paragraph{Design principle: three-way adaptive dispatch.}
We saturate all 32 lanes by flattening per-warp tile lists into a 1D task queue with one $(\text{Gaussian}, \text{tile})$ pair per lane (\Cref{fig:tilekey}). Single-tile Gaussians bypass the prefix sum, while large footprints use spatial sweeps that expose work within one Gaussian. The flatten path handles moderate footprints below 128 tiles, including the dominant 2--31 tile band, while footprints of at least 1024 tiles are distributed across the CTA.

\paragraph{Single-tile fast path.}
When a Gaussian's bbox covers a single tile, each lane independently performs one ellipse intersection test; on a hit, it claims a key offset via a single atomic increment and writes the key-value pair directly. Because there is no inter-lane dependency, processing one Gaussian per lane naturally saturates the warp. Routing the single-tile workload through this fast path completely bypasses the overhead of the cooperative scheduling that follows.

\paragraph{Multi-tile cooperative scheduling.}
Let $t_g$ denote the number of tiles covered by Gaussian $g$'s bbox. Initial classification uses each Gaussian's own footprint, followed by the sparse-warp rule below:
\begin{equation*}
\mathrm{path}(g) =
\begin{cases}
\text{single-tile fast path} & t_g = 1, \\
\text{flatten (cross-Gaussian task tiling)} & 2 \leq t_g < 128, \\
\text{fallback (cooperative spatial sweep)} & t_g \geq 128.
\end{cases}
\end{equation*}
A warp-level ballot forms a bitmask $\mathcal{M}$ of eligible flatten work. If at most two lanes remain in $\mathcal{M}$, their work also uses the warp sweep to avoid the prefix-sum overhead. Otherwise, a large footprint in the same input warp does not force these moderate footprints onto the sweep path.

\textbf{Fallback path.} A warp sweeps an $8\times4$ spatial window across a Gaussian's bbox. From 1024 tiles, the four warps in a 128-thread CTA take disjoint tile rows. The CTA holds up to 32 such giant footprints; additional ones fall back to their own warp. These paths retain the same intersection predicate and shading arithmetic.

\textbf{Flatten path.} An inclusive warp prefix sum of local tile counts $\tilde{t}_\ell$ gives cumulative counts $C_\ell$, with zero counts outside $\mathcal{M}$ and offsets $p_\ell=C_\ell-\tilde{t}_\ell$. Each batch assigns task $q=32b+\ell$ to lane $\ell$ when $q<T$, where $T=\sum_\ell\tilde{t}_\ell$. A six-step shuffle-based binary lifting search finds the first owner with $C_{\mathrm{owner}}>q$. Reciprocal division followed by an integer correction maps the residual $q-p_{\mathrm{owner}}$ to its exact row and column.

\section{Render kernel}
\label{sec:method-render}

This section unfolds two designs around the rendering kernel:
\Cref{sec:render-staging} strips Gaussian feature loading off the
critical path of pixel shading via asynchronous shared-memory
loading, and on this basis fixes the block size to one warp;
\Cref{sec:render-persistent} eliminates block-level tail latency via
a persistent kernel plus a centralized atomic counter. Both designs
act inside the rendering kernel; quantitative comparisons are
concentrated in \Cref{sec:eval}.

\subsection{Memory overlap via asynchronous shared-memory staging}
\label{sec:render-staging}

\begin{figure}[t]
    \centering
    \includegraphics[width=\linewidth]{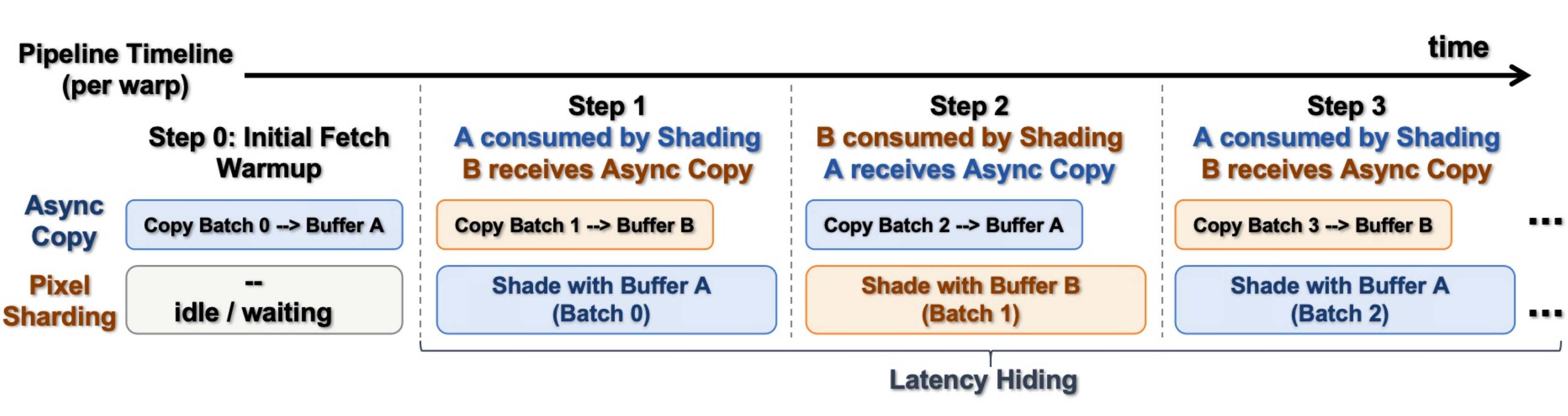}
    \caption{Async double-buffer pipeline timeline per warp. Step~0 prefetches the first feature batch. Thereafter, the warp shades the current shared-memory batch while the next batch is asynchronously copied into the alternate buffer. In steady state, feature-load latency is fully covered by the previous batch's shading work.}
    \label{fig:async}
\end{figure}

Pixel shading requires $40$~bytes of feature data per Gaussian, accessed via gather-style reads that inject hundreds of cycles of global memory latency. To remove these irregular reads from the critical path, we decouple memory I/O from compute via a producer--consumer pipeline (\Cref{fig:async}). We partition Gaussians into batches of size $B = 32$ to perfectly align with the GPU's warp execution model. This batch size is carefully chosen: $B < 32$ would underutilize memory bandwidth and increase instruction overhead, while $B > 32$ would linearly inflate the shared memory footprint and degrade Streaming Multiprocessor (SM) occupancy. Using double buffering, the hardware asynchronously fetches the next batch into shared memory while the kernel processes the current one, seamlessly overlapping data movement with shading.

To maximize the overlap window, the measured configuration uses a single warp ($32$ threads) per block and warp-level synchronization between batches. A warp maps to a $16 \times 16$ tile ($256$ pixels), processing eight pixels per thread. Each 32-Gaussian batch supplies $8192$ pixel-Gaussian interactions while the next $1280$-byte feature batch is prefetched. The persistent grid is sized using CUDA's occupancy query for the compiled kernel, and the benefit of this overlap is measured in \Cref{tab:ablation}.

\subsection{Tail elimination via persistent kernel with centralized tile dispatch}
\label{sec:render-persistent}

\begin{figure}[t]
    \centering
    \includegraphics[width=\linewidth]{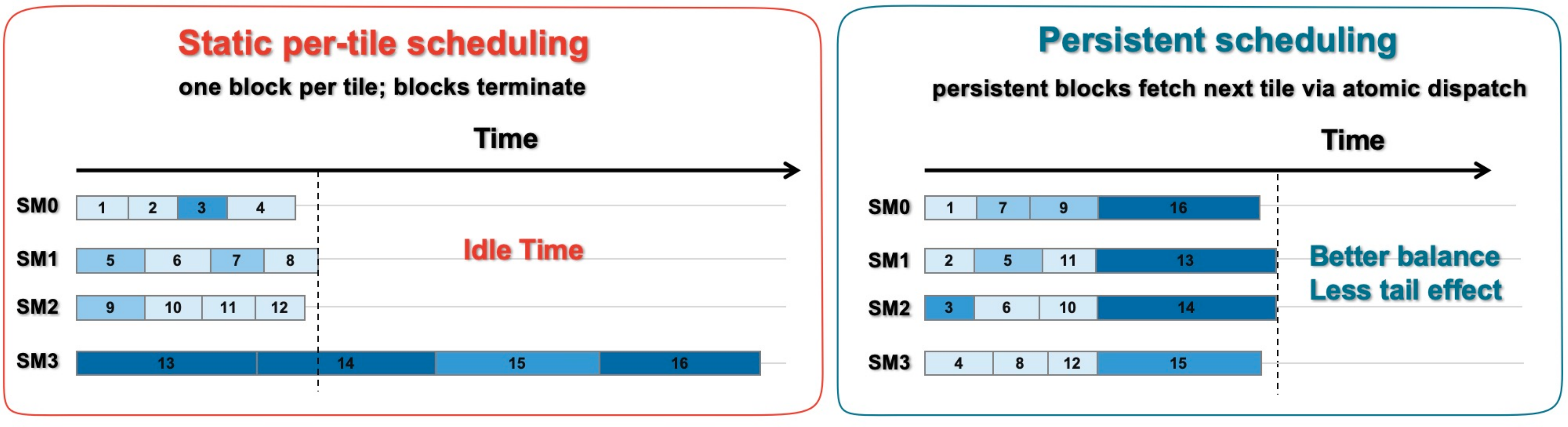}
    \caption{Persistent vs.\ static per-tile scheduling (\Cref{sec:render-persistent}). \emph{Left}: one-block-per-tile dispatch leaves a terminal long tail---once light tiles drain, the remaining hot tiles serialize on a few SMs while the rest sit idle. \emph{Right}: our persistent kernel keeps blocks resident and pulls work via a centralized atomic counter.}
    \label{fig:persistent}
\end{figure}

The spatial workload distribution in 3DGS is inherently heavy-tailed: highly occluded regions concentrate rendering operations into a few "hot" tiles, while sky and background tiles evaluate almost instantly. Our empirical measurements indicate that the top $1\%$ of tiles can account for $5\%$--$8\%$ of total $(\text{tile}, \text{Gaussian})$ interactions, with the heaviest tile requiring up to $21\times$ the computation of the median tile. Standard per-tile block scheduling---assigning one thread block per tile---suffers from two critical bottlenecks under this distribution. First, it incurs an independent block dispatch and state-initialization overhead that scales linearly with the tile count. Second, and more severely, it exposes the execution to hardware scheduling opacity: if the hardware queuing mechanism arbitrarily dispatches the remaining heavy tiles to the same SM near the end of the kernel execution, they will process serially. This strands other SMs in an idle state and artificially inflates the terminal idle time (\Cref{fig:persistent}, \emph{left}), severely bottlenecking the total wall-clock time.

\paragraph{Decoupled scheduling via persistent thread blocks.}
To bypass the hardware scheduler's blind spots, we decouple the block lifecycle from the tile workload (\Cref{fig:persistent}, \emph{right}). Adapting the persistent-thread paradigm proven on irregular GPU workloads such as ray traversal and general task management~\citep{aila2009_persistent,tzeng2010_gpu_tasks}, we launch a persistent kernel with a statically bounded number of blocks. Instead of terminating after processing a single tile, each resident block enters a continuous fetch-and-execute loop (\Cref{sec:render-staging}), claiming new tiles from a centralized global task queue. This architectural shift amortizes the block launch and cold-start overheads across multiple tiles.

\paragraph{Occupancy-driven grid sizing.}
The launch configuration is entirely agnostic to the scene's spatial resolution or tile count $T$. The grid size is strictly clamped to $\mathrm{SMs} \times K$, where $K$ is the maximum number of concurrent blocks an SM can accommodate given the stringent register and shared-memory constraints discussed in \Cref{sec:render-staging}. This ensures maximum theoretical occupancy from the onset while preventing the launch overhead associated with massive, scene-dependent grid dimensions.

\paragraph{Warp-coordinated dynamic fetching.}
The persistent blocks initialize by processing the first grid-sized batch of tiles. Upon completion of a tile, a block dynamically requests its next assignment via an atomic increment on a global counter (initialized to the grid size). To minimize synchronization overhead, this atomic fetch is executed solely by lane $0$ of the warp, and the retrieved tile index is subsequently broadcast to the remaining lanes via hardware warp-synchronous intrinsics.

\paragraph{Strict bound on terminal imbalance.}
Let $w_k$ denote the computational work of tile $k$. In naive per-tile scheduling, the makespan is highly sensitive to the stochastic placement of heavy tiles by the hardware scheduler. By employing a centralized atomic queue, our persistent kernel guarantees a dynamic work-stealing behavior: any idle SM immediately pulls the next available tile. Consequently, the terminal imbalance (the time other SMs wait for the final SM to finish) is strictly bounded by the processing time of the single heaviest tile, $\max_k w_k$, rather than the arbitrary clustering of multiple heavy tiles. This mathematical tightening of the tail latency drastically accelerates the kernel's completion phase.

\section{Evaluation}
\label{sec:eval}

This section addresses four primary questions: (i) how \polysplat\ compares to existing rasterizers in terms of forward-pass speed on the 76-target extended benchmark detailed in \Cref{sec:benchmark}, (ii) under which workload regimes these performance gains are sustained, (iii) which pipeline stages drive these improvements, and (iv) which individual component designs from \Cref{sec:method-preprocess,sec:method-render} are responsible for these stage-level gains. All headline results strictly adhere to a same-PLY, same-camera protocol, ensuring that each renderer processes identical model files and camera parameters across all targets.

\subsection{Experimental setup}
\label{sec:eval-setup}

\paragraph{Renderers.}
We benchmark \polysplat\ against four reference renderers: \flashgs, the \gsplat\ rasterizer, the official INRIA \threedgs\ rasterizer, and \flashthree. To ensure a fair comparison, all systems render images at identical resolutions using the exact same input models and camera parameters.

\paragraph{Benchmark.}
Our evaluation suite comprises $72$ unique scenes, yielding $76$ distinct PLY and camera-list targets grouped into $12$ dataset categories. This collection provides $1518$ camera-level samples, spanning model scales from approximately $0.1$~M to $56.5$~M Gaussians, and image resolutions with long edges ranging from $960$ to $9288$ pixels. The scenes represent a highly diverse array of environments, including indoor, outdoor, aerial, underwater, driving, and city-scale settings. Headline wall-clock measurements are conducted on a single NVIDIA H100 PCIe 80~GB GPU;  \Cref{sec:eval-hardware} reports results on additional GPUs.

\subsection{Main results}
\label{sec:eval-main}

\begin{figure}[t]
    \centering
    \includegraphics[width=\linewidth]{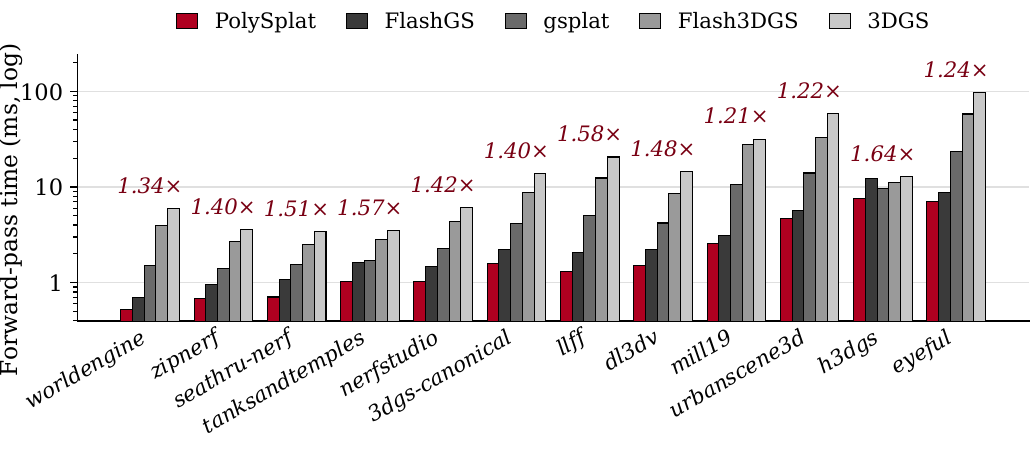}
    \caption{Per-dataset forward-pass time on H100 (ms, log scale), $76$ targets. Red labels average target-level \flashgs/\polysplat\ ratios within each dataset.}
    \label{fig:wallclock}
\end{figure}

\paragraph{Overall performance.}
\Cref{fig:wallclock} visualizes per-dataset forward-pass wall-clock for \polysplat\ and the four baselines.  \polysplat\ achieves speedups of $1.42\times$, $2.47\times$, $5.18\times$, and $7.87\times$ over \flashgs, \gsplat, \flashthree, and \threedgs, respectively.

\paragraph{Robust acceleration without performance regressions.}
As established in \Cref{sec:regime-verification}, \gsplat\ overtakes \flashgs\ on $9/63$ newly added targets in the low-resolution, high-primitive regime $\mathcal{J}$. \polysplat\ is faster than \flashgs\ on all $76$ targets. Across the $12$ dataset categories in \Cref{fig:wallclock}, mean speedups range from $1.21\times$ to $1.64\times$.

\begin{figure}[t]
\centering
\captionsetup{font=small}
\setlength{\stagepanelheight}{0.342\linewidth}
\setlength{\stagetablepanelheight}{0.252\linewidth}
\begin{minipage}[t]{0.60\linewidth}
  \centering
  \vspace{0pt}%
  \parbox[t][\stagepanelheight][t]{\linewidth}{%
    \centering
    \includegraphics[width=\linewidth]{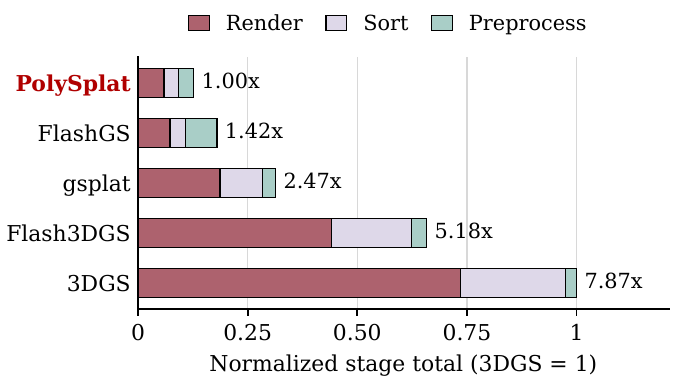}%
  }
  \caption{Dataset-balanced stage composition (preprocess / sort / render). Bar length is total time normalized by \threedgs; right labels report total time ratios relative to \polysplat.}
  \label{fig:stage-balanced}
\end{minipage}\hfill
\begin{minipage}[t]{0.38\linewidth}
  \centering
  \vspace{0pt}%
  \parbox[t][\stagetablepanelheight][t]{\linewidth}{%
   \centering
   \small
   \renewcommand{\arraystretch}{1.35}%
   \setlength{\tabcolsep}{3pt}%
   \begin{tabular*}{\linewidth}{@{}>{\raggedright\arraybackslash}p{0.54\linewidth}@{\extracolsep{\fill}}r r@{}}
    \toprule
    Metric & \polysplat & \gsplat \\
    \midrule
    Deadline-miss @ 1 vsync (\%)        & $\mathbf{0.00}$  & $99.72$  \\
    Throughput $\mu_{\mathrm{eff}}$ (fps) & $\mathbf{60.00}$ & $28.13$  \\
    Time above 100~ms HCI (\%)          & $\mathbf{0.00}$  & $96.94$  \\
    \bottomrule
   \end{tabular*}%
  }
  \vspace{7pt}
  \captionof{table}{Per-frame deadline behaviour over the $360$-frame Mill19 \texttt{Rubble} trajectory at $9216 \times 6912$ (case study of \Cref{sec:case-study}). Deadline-miss ratio uses a $1$-vsync firm deadline; the $100$~ms time-above-threshold reflects the ``instantaneous'' HCI boundary of \citet{card1991info}.}
  \label{tab:case-quant}
\end{minipage}
\end{figure}

\paragraph{Stage-level breakdown.}
\Cref{fig:stage-balanced} breaks down forward-pass GPU time into preprocessing, sorting, and rendering. For \polysplat, these stages account for $27.94\%$, $25.54\%$, and $46.52\%$ of total stage time, respectively, under dataset-balanced aggregation.

\paragraph{Rendering quality vs.\ reference.}
We evaluate rendering quality against ground-truth images on the same $76$-target benchmark, comparing \polysplat\ with the INRIA \threedgs\ reference. Across the $12$ datasets, \polysplat\ achieves dataset-balanced PSNR/SSIM of $24.03$~dB/$0.7430$, compared with $24.04$~dB/$0.7431$ for \threedgs. These results show that \polysplat\ maintains rendering quality comparable to the reference while accelerating the forward pass.

\subsection{Cross-hardware portability}
\label{sec:eval-hardware}

\Cref{tab:cross-hardware} summarizes speedups on H100, H20, A800, RTX 4090 D, and A40, using dataset-balanced geometric means over $76$ targets. The render kernel uses \texttt{cp.async} (compute capability 8.0+); Hopper preprocessing additionally uses TMA, while pre-Hopper devices use direct loads. The default path uses no thread-block clusters, DSMEM, or WGMMA. H100 is built for \texttt{sm\_90a}; H20, A800, RTX 4090 D, and A40 builds target \texttt{sm\_90}, \texttt{sm\_80}, \texttt{sm\_89}, and \texttt{sm\_86}.

\begin{table}[ht]
\caption{Dataset-balanced geometric-mean speedup of \polysplat\ over the four baselines on a range of NVIDIA SKUs spanning data-center and consumer tiers.}
\label{tab:cross-hardware}
\centering
\footnotesize
\setlength{\tabcolsep}{8pt}
\begin{tabular}{@{}l r r r r@{}}
\toprule
GPU & vs.\ \flashgs & vs.\ \gsplat & vs.\ \flashthree & vs.\ \threedgs \\
\midrule
H100 80\,GB HBM3       & $1.42\times$ & $ 2.47\times$ & $ 5.18\times$ & $7.87\times$ \\
H20                   & $ 1.36\times$ & $ 2.39\times$ & $ 4.99\times$ & $ 7.49\times$ \\
A800                  & $1.34\times$ & $ 2.34\times$ & $ 4.79\times$ & $ 7.39\times$ \\
RTX 4090 D            & $1.24\times$ & $ 2.21\times$ & $ 4.54\times$ & $ 6.80\times$ \\
A40                   & $1.18\times$ & $ 2.09\times$ & $ 4.39\times$ & $ 6.61\times$ \\
\bottomrule
\end{tabular}
\end{table}

\paragraph{Shared-sort bottleneck.}
Profiling on Garden shows sort shares of $23.61\%$, $22.03\%$, $28.21\%$, $46.90\%$, and $49.80\%$ on H100, H20, A800, RTX 4090 D, and A40, with bandwidth utilization of $81.82\%$, $80.31\%$, $90.72\%$, $93.91\%$, and $95.73\%$. These results are consistent with a tighter Amdahl limit on lower-bandwidth devices. The dataset-balanced stage composition is reported in \Cref{fig:stage-balanced}.

\subsection{Component ablations}
\label{sec:eval-ablation}

\Cref{tab:ablation} changes one design choice at a time in the fused implementation. Modes rotate within each camera's 50 measurement rounds after 10 warmup calls. Preprocess TMA, sorting, tile-range lookup, pixel arithmetic, and the early-exit cadence are shared except for the factor under test. Forced fallback and flatten also route giant footprints through the forced path, while retaining the single-tile fast path. Disabling render staging retains persistent scheduling; static dispatch retains staging.

Forcing one warp to sweep each multi-tile Gaussian raises E2E time by $29.52\%$ under dataset-balanced aggregation; force-flatten raises it by $20.94\%$. Both are slower on all $76$ targets. Disabling render staging has the largest measured penalty, $50.17\%$. Static per-tile blocks cost $2.32\%$ on average and are slower on $70/76$ targets, indicating a workload-dependent scheduling benefit. A separate 9K Rubble control uses the 20 canonical sampled cameras with doubled intrinsics and resolution: force-flatten increases mean time from $8.0312$ to $11.2187$~ms ($+39.69\%$). This control is distinct from the continuous trajectory in \Cref{sec:case-study}.
\begin{table}[t]
\caption{Per-component ablation, paired against \polysplat\ on the $76$-target benchmark; only the counterfactual under test changes between rows. ``Dataset-bal.\ $\Delta$'' is the arithmetic mean over the $12$ dataset buckets, ``Target-bal.\ $\Delta$'' over the $76$ targets, and ``slower'' counts targets where the counterfactual is strictly slower than \polysplat.}
\label{tab:ablation}
\centering
\footnotesize
\begin{tabular}{l l r r r}
\toprule
Design question & Counterfactual
& \makecell[r]{Dataset-bal.\\$\Delta$ (\%)}
& \makecell[r]{Target-bal.\\$\Delta$ (\%)}
& \makecell[r]{Slower\\targets} \\
\midrule
\multirow{2}{*}{Tile-key dispatch (\S\ref{sec:tilekey})}
  & one Gaussian per warp      & $+29.52$ & $+31.05$ & $76/76$ \\
  & force flatten path         & $+20.94$ & $+15.27$ & $76/76$ \\
\cmidrule(lr){1-5}
Shared-memory staging (\S\ref{sec:render-staging})
  & disable staging/batching   & $+50.17$ & $+70.43$ & $76/76$ \\
\cmidrule(lr){1-5}
Persistent scheduling (\S\ref{sec:render-persistent})
  & static per-tile blocks     & $+2.32$ & $+2.63$ & $70/76$ \\
\bottomrule
\end{tabular}
\end{table}
\section{Case study: sustained 60~Hz rendering on a 9K city-scale trajectory}
\label{sec:case-study}

Target applications of 3DGS---including immersive VR~\citep{franke2025_vrsplatting}, embodied agent simulation, and generative world model rollouts~\citep{zhao2025_drivedreamer4d}---demand strict adherence to a $60$~Hz motion-to-photon budget during continuous camera movement. We compare \polysplat\ against \gsplat\ under these constraints using a $6.0$~s, $360$-frame continuous flight through Mill19 \texttt{Rubble} ($3.19$~M Gaussians). The trajectory is rendered at $9216 \times 6912$ and replayed under the strict-order $1$-vsync ($16.67$~ms) queue protocol defined by \citet{liu2000realtime}.

\Cref{tab:case-quant} details system responsiveness. Because \gsplat's render time ($35.37$~ms median, $38.00$~ms max) consistently violates the $16.67$~ms budget, its input queue rapidly diverges: $99.72\%$ of vsync deadlines are missed, throughput collapses to $28.13$~fps, and latency peaks at $3.22$~s. The user experiences latency above the critical $100$~ms HCI threshold for $96.94\%$ of the trajectory, and \gsplat\ requires $6.78$~s just to drain the queue after input ceases. Conversely, \polysplat\ limits render times to $11.58$~ms per frame, successfully sustaining $60.00$~fps end-to-end without a single vsync or HCI threshold violation. This two-orders-of-magnitude gap in deadline-miss rate, rather than the ${\sim}3\times$ wall-clock gap alone, is what governs whether a rasterizer is deployable in the latency-critical 3DGS pipelines listed above.

\section{Conclusion}
\label{sec:conclusion}

We presented \polysplat, a workload-regime-aware forward rasterizer for 3D Gaussian Splatting. Warp-saturating emission, asynchronous render staging, and persistent tile scheduling address the bottlenecks exposed by the stratified benchmark. On H100, \polysplat\ achieves a $1.42\times$ dataset-balanced geometric-mean speedup over \flashgs\ with wins on all $76$ targets. Paired ablations quantify each component's contribution, and the measured 9K trajectory remains within one vsync under the specified 60~Hz queue replay. These results support evaluation by workload regime rather than a single canonical average.

\begin{ack}
This work is supported by the National Natural Science Foundation
of China (Grant Nos.~U23B2048 and U22B2037), the Beijing Municipal
Natural Science Foundation (Grant No.~L2603008), and the Fundamental
Research Funds for the Central Universities, Peking University.
\end{ack}

\appendix
\section{Reproducibility}
\label{app:repro}

This appendix specifies the hardware, software versions, build flags,
measurement protocol, and per-target manifest needed to reproduce
\Cref{tab:case-quant},\Cref{tab:cross-hardware},
 and \Cref{tab:ablation}. The benchmark uses a
strict same-PLY same-camera-list protocol (\Cref{sec:eval-setup});
each configuration entry below applies uniformly to all five compared
systems unless explicitly noted otherwise.
\subsection{Hardware}
\label{app:repro-hw}

All wall-clock measurements use a single NVIDIA H100 PCIe~80\,GB HBM3
GPU (compute capability $9.0$, $132$ streaming multiprocessors,
$\sim$$2.0$\,TB/s HBM3 memory bandwidth on the PCIe SKU, ECC enabled,
persistence mode on). The GPU is selected by setting \texttt{CUDA\_VISIBLE\_DEVICES}
to a single index so that no rasterization step ever observes more
than one device; we do not measure or claim multi-GPU rasterization.
Maximum graphics clock is $1{,}980$\,MHz and maximum memory clock is
$2{,}619$\,MHz. The host
machine is a dual-socket Intel Xeon Gold 6448Y (128 logical cores).
Host CPU and DRAM characteristics have negligible impact on the
reported numbers because timing brackets only the rasterization call
under \texttt{cudaDeviceSynchronize}.

\subsection{Software}
\label{app:repro-sw}

\Cref{tab:repro-soft} lists the version pin or commit hash of every
component required to reproduce the measurements. Components above
the rule are environment-level; components below the rule are the
five rasterizers under comparison.

\begin{table}[ht]
\caption{Software versions and commit hashes .
Renderer commits are pinned at the SHA observed at measurement time
(May 2026). \texttt{gsplat} is shared by both \gsplat\ and \flashthree\
as a backend dependency; the renderer commits below select which
forward kernel is invoked.}
\label{tab:repro-soft}
\centering
\footnotesize
\setlength{\tabcolsep}{6pt}
\begin{tabular}{l l}
\toprule
Component & Version / commit \\
\midrule
OS                 & Ubuntu 22.04.5 LTS (Linux 5.14.0-284.25.1.el9\_2) \\
NVIDIA driver      & $580.65.06$ \\
CUDA toolkit       & $12.8$ (\texttt{nvcc} $12.8.93$) \\
Python             & $3.11.13$ \\
PyTorch            & $2.8.0{+}\mathrm{cu}128$ \\
\midrule
\polysplat         & commit \texttt{0e6f8f7} on branch \texttt{exp/pre-opt-baseline} \\
\flashgs           & commit \texttt{cdfc4e4} \\
\flashthree        & commit \texttt{83b6524} \\
\gsplat            & PyPI release $1.4.0$ \\
\threedgs          & official INRIA reference rasterizer at the standard public release \\
\bottomrule
\end{tabular}
\end{table}

\subsection{Licenses for software components}
\label{app:repro-licenses}

\Cref{tab:repro-licenses} lists the license under which each
component of \Cref{tab:repro-soft} is distributed, as declared by
the upstream release at the time of access (May 2026). \polysplat's
source code will be released under the MIT License upon publication,
matching \flashgs. The reference \threedgs\ rasterizer of
\citet{kerbl2023_3dgs} is distributed under a non-commercial
research-only license (the Inria/MPII ``Gaussian-Splatting Research
License''). \flashthree\ is, at the time of measurement, an
author-provided pre-release of \citet{wang2025_flash3dgs}; the
upstream open-source release and its final license are forthcoming.

\begin{table}[ht]
\caption{Licenses of the software components of \Cref{tab:repro-soft}.
\polysplat's planned license is MIT, matching \flashgs. The
\threedgs\ baseline carries a non-commercial research-only license;
our use is research-only.}
\label{tab:repro-licenses}
\centering
\footnotesize
\setlength{\tabcolsep}{6pt}
\begin{tabular}{l l}
\toprule
Component & License \\
\midrule
OS (Ubuntu 22.04)  & various open-source (per Ubuntu release) \\
NVIDIA driver      & NVIDIA proprietary EULA \\
CUDA toolkit 12.8  & NVIDIA CUDA EULA \\
Python 3.11        & PSF License \\
PyTorch 2.8.0      & BSD-3 \\
\midrule
\polysplat         & MIT (planned, upon publication) \\
\flashgs           & MIT \\
\flashthree        & pre-release; upstream license forthcoming \\
\gsplat            & Apache-2.0 \\
\threedgs          & Inria/MPII Gaussian-Splatting Research License (non-commercial) \\
\bottomrule
\end{tabular}
\end{table}

\subsection{Build flags}
\label{app:repro-build}

All four CUDA rasterizers (\polysplat, \flashgs, \flashthree, \threedgs)
are compiled against compute capability \texttt{sm\_90} so that the
emitted SASS is specialised for H100 rather than down-ranked to a
shared-baseline ISA. Host-side flags follow the upstream \flashgs\ build
recipe and are reused unchanged for all comparators that share that
recipe (\polysplat, \flashgs):
\texttt{-O3}, \texttt{-DNDEBUG}, \texttt{-std=c++17} for the host
compiler, and \texttt{-O3}, \texttt{-{}-use\_fast\_math},
\texttt{-{}-extra-device-vectorization}, \texttt{-Xptxas="-O3"} for
\texttt{nvcc}. The \gsplat\ wheel is the unmodified PyPI 1.4.0
release; \threedgs\ uses the upstream INRIA build recipe with the
same \texttt{sm\_90} target. 

\subsection{Measurement protocol}
\label{app:repro-protocol}

\paragraph{Camera sampling.}
For each scene we list the cameras of the upstream training corpus,
sort them by frame index, and select every $20$th camera (stride-$20$
uniform sampling). When this would yield fewer than $20$ cameras for
small-trajectory scenes (e.g.\ certain \emph{seathru-nerf}
captures), we fall back to a denser stride that still draws cameras
uniformly across the trajectory. The same per-target camera list is fed to all five systems.

\paragraph{Per-camera timing.}
For each camera we run $10$ untimed warmup iterations followed by
$50$ measured iterations. Each iteration synchronises the device with
\texttt{cudaDeviceSynchronize}, takes a host-side high-resolution
timestamp, invokes a single rasterization call, synchronises the
device again, and records the wall-clock interval. The reported
per-camera mean is the arithmetic mean of these $50$ samples.

\paragraph{PLY input.}
All five systems consume the $30{,}000$-iteration training checkpoint
of the upstream training pipeline---a single PLY file per target,
identical across rasterizers. We do not re-fit, re-prune, or re-pack
the SH coefficients between runs.

\subsection{Compute resources}
\label{app:repro-compute}

This subsection accounts for the GPU time and the peak GPU memory
consumed by the experiments.
All figures are single-GPU H100 PCIe 80\,GB hours; no multi-GPU or
multi-node experiment was run.

\paragraph{Per-call latency.}
A single rasterization call ranges from $0.63$~ms
(\emph{worldengine\_navtest}, \polysplat) to $96.4$~ms
(\emph{eyeful}, \threedgs). The per-camera measurement is $60$ such calls
($10$ warmup~$+$~$50$ timed) under \texttt{cudaDeviceSynchronize};
the per-target run multiplies this by $20$ stride-sampled cameras
and the $5$ rasterizers under comparison.

\paragraph{Profiling and exploratory compute.}
Beyond the reported and verification runs, the project consumed
approximately $3$~GPU-hours of Nsight Compute and \texttt{nvprof}
captures used to validate the per-stage attribution of
\Cref{sec:eval-ablation} (instrumented kernels run roughly
$50\times$--$100\times$ slower than untraced timing, so even a
small target subset is significant in wall-clock terms). Kernel
prototyping, regression testing of intermediate \polysplat\ commits,
and ablation configurations that did not enter the final paper
account for an estimated $\sim$$60$~GPU-hours of additional
exploratory compute. We therefore put the full project footprint at
$\sim$$70$--$80$ H100 PCIe 80\,GB-hours.

\paragraph{Peak GPU memory.}
Per-target HBM3 utilisation is dominated by the PLY representation
and per-tile auxiliary buffers. Across the $76$ targets it ranges
from $\sim$$0.3$~GB on \emph{worldengine\_navtest} ($0.10$~M
Gaussians) to $\sim$$28$~GB on \emph{h3dgs} \texttt{campus\_full}
($56.5$~M Gaussians, the worst case in the benchmark); the median
target uses $1$--$2$~GB. All $76$ targets fit within the $80$~GB
envelope of a single H100 PCIe SKU. The case study of
\Cref{sec:case-study}, rendered at $9216 \times 6912$ on Mill19
\texttt{Rubble} ($3.19$~M Gaussians), peaks at $\sim$$3.4$~GB.

\paragraph{No training in scope.}
The reported numbers cover the inference-time forward pass only.
All PLYs are the $30{,}000$-iteration checkpoint of the upstream
training pipeline of \citet{kerbl2023_3dgs}
(\Cref{app:repro-protocol}); any compute associated with that
pipeline is upstream of this paper and is not included in the
budget above.
\section{Limitations and scope}
\label{app:limitations}

\paragraph{Cross-architecture scope.}
The headline measurements use a single NVIDIA H100 PCIe~80\,GB GPU
; \Cref{tab:cross-hardware} additionally reports dataset-balanced geometric-mean speedups across a diverse set of GPUs spanning Hopper, Ampere, and Ada architectures, including H100, H20, A800, A40, and RTX 4090 D. Beyond the populated rows of
\Cref{tab:cross-hardware} we make no claim about portability to
earlier NVIDIA architectures or to non-NVIDIA accelerators. The
persistent-kernel concurrency, register budget, and warp-aligned
batch size of \Cref{sec:method-render} are tuned against H100 SM
resource limits and would have to be re-fit for execution units with
materially different SIMT width or per-SM block capacity.

\section{Broader impacts}
\label{app:broader-impacts}

This appendix discusses the broader societal impacts of \polysplat\
in both directions. Because \polysplat\ is a forward-pass rasterizer
that accelerates an existing rendering primitive without altering its
inputs or outputs, its impact is mediated by the downstream
applications it enables.

\paragraph{Positive impacts.}
The interactivity result of \Cref{sec:case-study}---sustained $60$~Hz,
$1$-vsync-stable rendering of a $9216 \times 6912$ city-scale
trajectory where prior rasterizers diverge---directly supports three
classes of interactive applications motivated in the introduction:
immersive VR and head-mounted display
rendering~\citep{franke2025_vrsplatting}, where queue divergence
manifests as motion-to-photon lag and, in clinical or training
settings, simulator sickness; embodied-agent simulation and
generative world-model rollouts~\citep{zhao2025_drivedreamer4d},
where the rasterizer is the inner-loop bottleneck and the
$2$--$6\times$ speedup translates linearly into reduced GPU-hours
and energy per simulated trajectory; and city-scale digital twins or
large-scene visualisation that today trade interactivity for
fidelity. The same speedups reduce the per-frame energy draw of
equivalent 3DGS workloads.

\paragraph{Potential negative or dual-use impacts.}
\polysplat\ is a forward rasterizer for a pre-trained 3DGS
representation; it does not generate scene content or produce
synthetic photographs from scratch, so the classical generative-AI
risks (e.g.\ deepfake media) do not apply directly. Two indirect
risks are worth naming. First, faster rasterization of
high-resolution captured scenes lowers the cost of immersive replay
of real locations, which has dual-use implications for surveillance,
reconnaissance, or unconsented location reconstruction when the
upstream capture itself is non-consensual---a risk inherent to 3DGS
as a representation rather than specific to our acceleration. Second,
large-scale interactive simulators built on 3DGS can be applied to
beneficial ends (autonomous-driving safety, robotics training,
education) or to harmful ones (combat/surveillance training); our
work makes both classes of simulator cheaper without distinguishing
between them.


\newpage
\section*{NeurIPS Paper Checklist}

\begin{enumerate}

\item {\bf Claims}
    \item[] Question: Do the main claims made in the abstract and introduction accurately reflect the paper's contributions and scope?
    \item[] Answer: \answerYes{}.
    \item[] Justification: The abstract and introduction state the paper's scope, the workload-regime motivation, the three system mechanisms, the 76-target benchmark, and the reported speedups; the corresponding evidence is presented in Sections~\ref{sec:benchmark}--\ref{sec:case-study}.

\item {\bf Limitations}
    \item[] Question: Does the paper discuss the limitations of the work performed by the authors?
    \item[] Answer: \answerYes{}.
    \item[] Justification: \Cref{app:limitations} records the scope of the reported results---the headline measurements use a single NVIDIA H100 PCIe~80\,GB GPU, with cross-hardware portability additionally reported on a consumer-tier RTX 4090 (Ada) and a data-center H20 in \Cref{tab:cross-hardware}; beyond those populated rows we make no claim about portability to earlier NVIDIA architectures or to non-NVIDIA accelerators.

\item {\bf Theory assumptions and proofs}
    \item[] Question: For each theoretical result, does the paper provide the full set of assumptions and a complete (and correct) proof?
    \item[] Answer: \answerNA{}.
    \item[] Justification: The paper does not present formal theorems or proofs. The scheduling bound in Section~\ref{sec:render-persistent} is used as an informal systems argument rather than a formal theoretical result.

    \item {\bf Experimental result reproducibility}
    \item[] Question: Does the paper fully disclose all the information needed to reproduce the main experimental results of the paper to the extent that it affects the main claims and/or conclusions of the paper (regardless of whether the code and data are provided or not)?
    \item[] Answer: \answerYes{}.
    \item[] Justification: Reproducibility details are documented in \Cref{app:repro}: the single-GPU H100 PCIe 80GB hardware, the software versions and commit hashes for all five compared systems, the same-PLY same-camera measurement protocol with 10 warmup + 50 measured iterations under cudaDeviceSynchronize bracketing, and the per-target manifest covering all 76 measurement targets.

\item {\bf Open access to data and code}
    \item[] Question: Does the paper provide open access to the data and code, with sufficient instructions to faithfully reproduce the main experimental results, as described in supplemental material?
    \item[] Answer: \answerYes{}.
    \item[] Justification: The source code for \polysplat, together with the 76-target benchmark manifest---including the per-target camera lists, the stride-$20$ sampling indices, and the build flags described in \Cref{app:repro-build}---is publicly available at \url{https://github.com/PKU-DAIR/PolySplat.git} under the MIT License. The experiments rely on publicly available datasets and baseline renderers pinned at the commit hashes listed in \Cref{tab:repro-soft}, so each external dependency is independently obtainable. \Cref{app:repro} additionally documents the hardware, software, build flags, measurement protocol, and per-target manifest needed to re-run the benchmark end-to-end.

\item {\bf Experimental setting/details}
    \item[] Question: Does the paper specify all the training and test details (e.g., data splits, hyperparameters, how they were chosen, type of optimizer) necessary to understand the results?
    \item[] Answer: \answerYes{}.
    \item[] Justification: Sections~\ref{sec:benchmark} and~\ref{sec:eval} describe the benchmark scale, target counts, sampling protocol, compared renderers, wall-clock metric, quality metric, and GPU used for evaluation.

\item {\bf Experiment statistical significance}
    \item[] Question: Does the paper report error bars suitably and correctly defined or other appropriate information about the statistical significance of the experiments?
    \item[] Answer: \answerNo{}.
    \item[] Justification: The paper reports paired target counts and aggregate means, but it does not include error bars, confidence intervals, or a statistical significance test for the reported speedups.

\item {\bf Experiments compute resources}
    \item[] Question: For each experiment, does the paper provide sufficient information on the computer resources (type of compute workers, memory, time of execution) needed to reproduce the experiments?
    \item[] Answer: \answerYes{}.
    \item[] Justification: \Cref{app:repro-hw} specifies the compute worker (a single NVIDIA H100 PCIe 80\,GB GPU on a dual-socket Intel Xeon Gold 6448Y host); \Cref{app:repro-compute} reports the per-table GPU-time budget, the peak GPU-memory range across the 76 benchmark targets ($\sim$$0.3$--$28$~GB of HBM3) and the case-study workload ($\sim$$3.4$~GB at $9216 \times 6912$), and an estimate of the full project compute footprint ($\sim$$70$--$80$ single-GPU H100 PCIe 80\,GB-hours, including verification re-runs and the exploratory profiling, kernel prototyping, and unselected ablation configurations that lie outside the reported tables).

\item {\bf Code of ethics}
    \item[] Question: Does the research conducted in the paper conform, in every respect, with the NeurIPS Code of Ethics \url{https://neurips.cc/public/EthicsGuidelines}?
    \item[] Answer: \answerYes{}.
    \item[] Justification: The work is a systems and benchmarking study over 3DGS rasterization and does not introduce human-subject experiments, private data collection, or sensitive personal-data processing.

\item {\bf Broader impacts}
    \item[] Question: Does the paper discuss both potential positive societal impacts and negative societal impacts of the work performed?
    \item[] Answer: \answerYes{}.
    \item[] Justification: \Cref{app:broader-impacts} discusses both directions: it grounds the positive societal impacts in the case study of \Cref{sec:case-study}---sustained $1$-vsync-stable interactive rendering enables immersive VR/HMD use~\citep{franke2025_vrsplatting}, embodied-agent and world-model simulation~\citep{zhao2025_drivedreamer4d}, and city-scale interactive visualisation, with a corresponding reduction in per-frame energy draw---and names two indirect or dual-use risks (cheaper immersive replay of real-world captures with surveillance / unconsented-reconstruction implications, and dual-use training simulators) that follow from making 3DGS rasterization faster.

\item {\bf Safeguards}
    \item[] Question: Does the paper describe safeguards that have been put in place for responsible release of data or models that have a high risk for misuse (e.g., pre-trained language models, image generators, or scraped datasets)?
    \item[] Answer: \answerNA{}.
    \item[] Justification: The paper does not release high-risk pretrained language models, image generators, or scraped datasets requiring special safeguards.

\item {\bf Licenses for existing assets}
    \item[] Question: Are the creators or original owners of assets (e.g., code, data, models), used in the paper, properly credited and are the license and terms of use explicitly mentioned and properly respected?
    \item[] Answer: \answerYes{}.
    \item[] Justification: \Cref{tab:repro-licenses} (\Cref{app:repro-licenses}) lists the licenses of all software components used in our experiments, including the four renderer baselines (\flashgs, \gsplat, \flashthree, and \threedgs) and the environment stack in \Cref{tab:repro-soft}. The original developers are credited through the corresponding citations in \Cref{tab:repro-soft}. Non-commercial or research-only restrictions associated with \threedgs, \emph{tanksandtemples}, \emph{h3dgs}, \emph{eyeful}, \emph{dl3dv}, and \emph{urbanscene3d} are explicitly identified and fully respected; all such components are used solely for research purposes.
    
\item {\bf New assets}
    \item[] Question: Are new assets introduced in the paper well documented and is the documentation provided alongside the assets?
    \item[] Answer: \answerYes{}.
    \item[] Justification: We introduce two new assets: (i) the \polysplat\ source code and (ii) the $76$-target extended benchmark specification. The \polysplat\ repository documents the implementation, intended use, hardware and software requirements, known limitations, and license. The benchmark is documented through a per-target manifest specifying the datasets and scenes, camera lists, sampling indices, and build configurations required to reproduce each target, together with the applicable upstream data licenses. Because the benchmark is constructed from existing public datasets, we distribute the benchmark specification and manifest rather than redistributing upstream PLY files where their licenses do not permit redistribution. The \polysplat\ source code is publicly available at \url{https://github.com/PKU-DAIR/PolySplat.git} under the MIT License, and the benchmark manifest is released alongside the source code.
    
\item {\bf Crowdsourcing and research with human subjects}
    \item[] Question: For crowdsourcing experiments and research with human subjects, does the paper include the full text of instructions given to participants and screenshots, if applicable, as well as details about compensation (if any)?
    \item[] Answer: \answerNA{}.
    \item[] Justification: The paper does not involve crowdsourcing or human-subject experiments.

\item {\bf Institutional review board (IRB) approvals or equivalent for research with human subjects}
    \item[] Question: Does the paper describe potential risks incurred by study participants, whether such risks were disclosed to the subjects, and whether Institutional Review Board (IRB) approvals (or an equivalent approval/review based on the requirements of your country or institution) were obtained?
    \item[] Answer: \answerNA{}.
    \item[] Justification: The paper does not involve crowdsourcing or human-subject experiments, so IRB approval is not applicable.

\item {\bf Declaration of LLM usage}
    \item[] Question: Does the paper describe the usage of LLMs if it is an important, original, or non-standard component of the core methods in this research? Note that if the LLM is used only for writing, editing, or formatting purposes and does \emph{not} impact the core methodology, scientific rigor, or originality of the research, declaration is not required.
    \item[] Answer: \answerNA{}.
    \item[] Justification: The core method and experiments do not use LLMs as an important, original, or non-standard component.

\end{enumerate}

\end{document}